\RequirePackage[T1]{fontenc}
\documentclass[conference]{IEEEtran}
\usepackage{amsmath,amssymb,graphicx,booktabs,url}
\usepackage[hidelinks]{hyperref}
\graphicspath{{figures/}}
\title{Automatic Detection and Classification of Diabetic Retinopathy Stages Using CNN}
\author{\IEEEauthorblockN{Ratul Ghosh}\IEEEauthorblockA{Department of Electronics\\and Communication Technology\\Indian Institute of Information Technology\\Allahabad, Uttar Pradesh 211011\\imm2014007@iiita.ac.in}\and
\IEEEauthorblockN{Kuntal Ghosh}\IEEEauthorblockA{Machine Intelligence Unit\\Indian Statistical Institute\\Kolkata, West Bengal 700108\\kuntal@isical.ac.in}\and
\IEEEauthorblockN{Sanjit Maitra}\IEEEauthorblockA{Indian Statistical Institute\\North-East Centre\\Tezpur, Assam 784028\\sanjit@isine.ac.in}}
\begin{document}
\maketitle
\begin{abstract}
A convolutional neural network (CNN) approach is described for diabetic retinopathy (DR) grading from color fundus photographs. The pipeline combines image preprocessing, augmentation, non-local means denoising, and CNN classification implemented with Theano. The dataset contains 35,126 labeled images across five DR severity classes. In this corrected reconstruction, evaluation is calculated from the historical confusion matrix, which contains 3,190 validation images. It yields five-class accuracy of 80.72\%, binary DR-versus-no-DR accuracy of 87.27\%, binary DR sensitivity of 67.19\%, and quadratic weighted kappa of 0.727. These calculations supersede the inconsistent headline accuracy claims in the original manuscript. The original training code, prediction files, and split identifiers were unavailable during reconstruction, so these values are an arithmetic audit of the reported matrix, rather than a new experimental evaluation. Minority-class recall remains limited.
\end{abstract}
\begin{center}\small\textit{Corrected reconstruction of the authors' 2017 SPIN paper, DOI: \href{https://doi.org/10.1109/SPIN.2017.8050011}{10.1109/SPIN.2017.8050011}. The original LaTeX source was unavailable. Text and tables were reconstructed from the author-supplied PDF; figures were recovered from that PDF. No models were retrained. Affiliations describe the original work.}\end{center}

\section{Introduction}
Diabetic retinopathy (DR) damages the retinal vasculature and can threaten vision in people with diabetes. The burden of diabetes motivates scalable screening and timely referral~\cite{engelgau,kaveeshwar,williams}. Screening commonly uses color fundus photographs reviewed by trained clinicians. Manual grading requires expertise and time, which can constrain access to screening.

Automated analysis of retinal photographs aims to support identification of abnormalities such as microaneurysms and hemorrhages. Earlier approaches used support vector machines (SVMs)~\cite{giraddi} and other classification methods reviewed in~\cite{mookiah}. Many approaches distinguish DR from no DR, whereas severity grading requires discrimination among multiple classes.

This paper describes a CNN pipeline for five-class DR grading using the Kaggle diabetic retinopathy dataset. The historical work used preprocessing, augmentation, denoising, and class balancing. This reconstruction preserves the reported experimental description while correcting arithmetic and terminology where the available evidence permits. It does not establish clinical suitability or replace external validation.

\section{Related Work}
Wang et al.~\cite{wang} used a CNN feature extractor with three heads at different network depths, followed by random forests, for retinal blood vessel segmentation. They reported accuracies of approximately 0.97 and 0.98 on DRIVE~\cite{staal} and STARE, respectively. These are vessel-segmentation results and are not directly comparable with image-level DR grading accuracy.

Melinscak et al.~\cite{melinscak} applied a deep max-pooling CNN to vessel segmentation. The reported architecture included four convolutional layers, four max-pooling layers, and two fully connected layers, with accuracy around 0.94. Adarsh and Jeyakumari~\cite{adarsh} extracted vessels, exudates, microaneurysms, and texture features for a multiclass SVM. They reported accuracies of 0.96 and 0.946 on DIARETDB0 and DIARETDB1. Differences in datasets, tasks, and evaluation protocols prevent a controlled comparison with the present results.

\section{Dataset}
\subsection{Overview}
\begin{figure}[t]\centering\includegraphics[width=\linewidth]{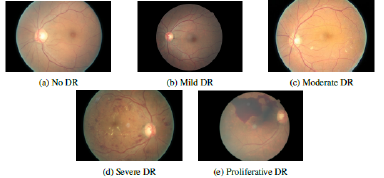}\caption{Examples of DR severity stages, recovered from the original manuscript.}\label{fig:stages}\end{figure}

The images are from the Kaggle Diabetic Retinopathy Detection dataset, maintained with EyePACS and made available through the competition.\footnote{\url{https://www.kaggle.com/c/diabetic-retinopathy-detection/data}} Each photograph was assigned a severity label by a clinician. The labels are 0 (no DR), 1 (mild non-proliferative DR), 2 (moderate non-proliferative DR), 3 (severe non-proliferative DR), and 4 (proliferative DR). Figure~\ref{fig:stages} illustrates these stages.

\subsection{Class Imbalance}
Table~\ref{tab:distribution} gives the class counts reported in the historical manuscript. They sum to 35,126 images. Percentages have been recalculated from the counts. Class 0 accounts for 73.48\% of images, so overall accuracy alone can conceal poor performance on disease classes.
\begin{table}[t]\centering\caption{Dataset class distribution (rounded percentages). NPDR: non-proliferative DR.}\label{tab:distribution}\begin{tabular}{lrr}\toprule Class & Images & Percentage\\\midrule No DR & 25,810 & 73.48\%\\Mild NPDR & 2,443 & 6.95\%\\Moderate NPDR & 5,292 & 15.07\%\\Severe NPDR & 873 & 2.49\%\\Proliferative DR & 708 & 2.02\%\\\midrule Total & 35,126 & 100\%\\\bottomrule\end{tabular}\end{table}

\section{Preprocessing and Feature Learning}
\subsection{Image Preparation}
The historical description gives an input image size of approximately $3000\times2000$ pixels. Images were cropped and resized to $512\times512$ pixels to fit the available computational resources. ImageMagick's \texttt{convert} utility was used to trim blank image borders. The exact crop rules and original image-size distribution were not recoverable from the PDF.

\subsection{Data Augmentation}
\begin{figure}[t]\centering\includegraphics[width=\linewidth]{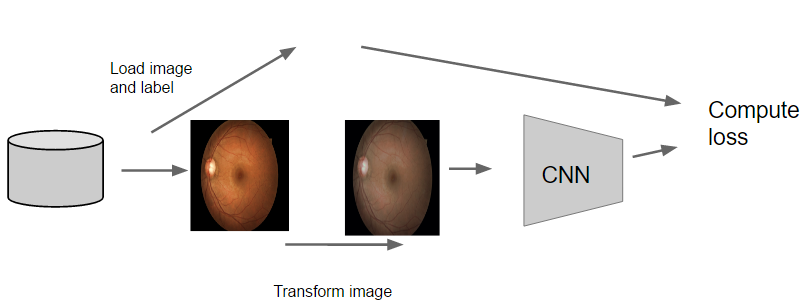}\caption{Image transformation and CNN processing pipeline.}\label{fig:augmentation}\end{figure}

The reported augmentation procedure adjusted brightness and rotated both original and brightness-adjusted images by $90^\circ$ and $180^\circ$, yielding six variants per input when the unrotated images are included. Figure~\ref{fig:augmentation} illustrates the processing pipeline. Brightness adjustment was performed in floating-point representation before conversion back to the image datatype. The original description does not specify the brightness offset, clipping behavior, or randomization settings, so those implementation details cannot be reconstructed reliably. Augmentation encourages robustness to orientation and illumination changes; it does not establish invariance to them.

\subsection{Normalization and Denoising}
\begin{figure}[t]\centering\includegraphics[width=\linewidth]{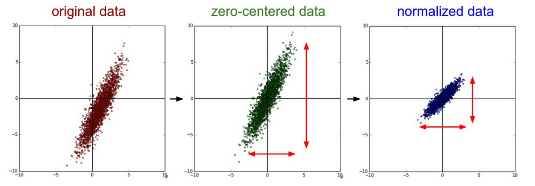}\caption{Illustration of zero-centering and normalization.}\label{fig:normalization}\end{figure}

The reported normalization procedure subtracts a mean and divides by the corresponding standard deviation. Figure~\ref{fig:normalization} illustrates centering and scaling. The PDF does not specify whether these statistics were computed per image, per channel, or across the training dataset.

\begin{figure}[t]\centering\includegraphics[width=.85\linewidth]{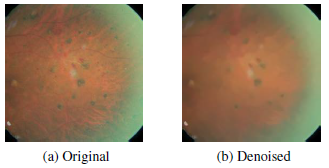}\caption{Original and denoised retinal image crops.}\label{fig:denoising}\end{figure}

Non-local means denoising~\cite{buades} was reported as a preprocessing step. With noisy image $x$, pixel $j$, channel $i$, and search neighborhood $B(j,r)$, its weighted-average form is
\begin{equation}\widehat{x}_i(j)=\frac{1}{C(j)}\sum_{k\in B(j,r)}w(j,k)x_i(k),\label{eq:nlm}\end{equation}
\begin{equation}C(j)=\sum_{k\in B(j,r)}w(j,k).\end{equation}
The weights decrease with patch dissimilarity. Equation~\ref{eq:nlm} corrects the original expression's repeated $x(j)$ inside the sum, which would otherwise cancel the weighting after normalization. The denoising bandwidth, patch size, and search radius used in the historical implementation are unavailable. Figure~\ref{fig:denoising} shows the original before-and-after example.

\section{Modeling Techniques}
\subsection{Network Architecture}
\begin{figure}[t]\centering\includegraphics[width=.95\linewidth]{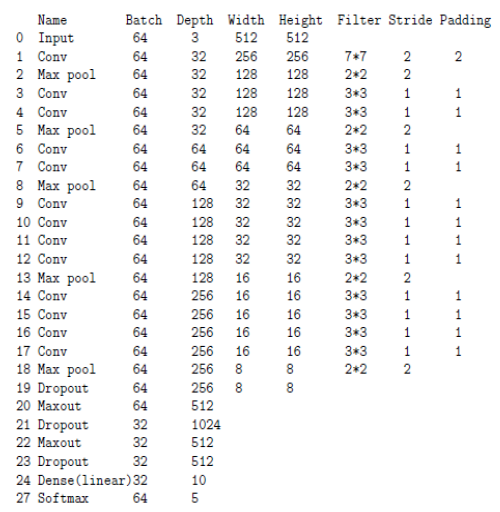}\caption{Architecture diagram recovered from the historical PDF. The diagram contains unresolved changes in batch size and dense/output dimensions. It records the historical description rather than an executable, verified specification.}\label{fig:architecture}\end{figure}

The original architecture diagram is reproduced in Fig.~\ref{fig:architecture}. The network uses convolution, pooling, nonlinear activation, dropout, and dense classification operations. These are operation types, rather than a claim that the network has only six layers.

\subsubsection{Convolution}
Learned kernels are convolved with the input or intermediate feature maps. Stacked convolutional layers learn increasingly complex representations. The architecture diagram reports a $7\times7$ initial kernel and subsequent $3\times3$ kernels.

\subsubsection{Max Pooling}
The reported model uses $2\times2$ max pooling to reduce spatial dimensions. Pooling reduces computation in later layers and provides some local tolerance to translations. It does not guarantee translation invariance.

\subsubsection{Activation}
The manuscript reports leaky rectified units with negative slope 0.01 after convolutional and fully connected layers. It also refers to parametric rectified linear units (PReLU)~\cite{he}. These descriptions are not equivalent: a fixed negative slope describes a leaky ReLU, whereas PReLU learns that slope. Without training code, the activation actually used cannot be established beyond this ambiguity.

\subsubsection{Dropout}
Dropout randomly suppresses units during training~\cite{srivastava}. For keep probability $p$, a mask $m_i\sim\operatorname{Bernoulli}(p)$ is applied to activation $h_i$. Under inverted dropout, the training activation is $m_i h_i/p$. The original text's description of leaving inactive units unchanged is incorrect. The historical implementation's scaling convention is unknown. A probability of 0.50 was reported.

\subsubsection{Dense and Classification Layers}
Fully connected layers combine learned features. The reported classifier produces five severity-class scores, followed by softmax. The architecture image also includes maxout operations and a dense layer labeled with output size 10 before a five-output softmax. The intermediate mapping is not specified, so no missing layer is inferred here.

\subsection{Weight Initialization}
The historical manuscript states that Xavier initialization~\cite{glorot} was used. Standard Xavier initialization sets a scale using both fan-in and fan-out. For example, its uniform form is
\begin{equation}W_{ab}\sim\mathcal{U}\!\left(-\sqrt{\frac{6}{n_{\mathrm{in}}+n_{\mathrm{out}}}},\sqrt{\frac{6}{n_{\mathrm{in}}+n_{\mathrm{out}}}}\right).\end{equation}
This is the reference definition, not a recovered implementation. The PDF's original random-number expression did not define a distribution and did not substantiate its Xavier attribution. The actual initializer cannot be verified without code.

\subsection{Loss Function}
For class scores $f_j$ and true class $y_i$, the per-example softmax cross-entropy is
\begin{equation}L_i=-\log\frac{\exp(f_{y_i})}{\sum_j\exp(f_j)}.\end{equation}
Softmax converts scores into normalized class probabilities for this loss. Normalization alone does not establish calibration.

\subsection{Regularization}
\begin{figure}[t]\centering\includegraphics[width=.9\linewidth]{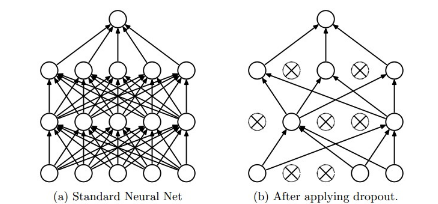}\caption{Schematic of dropout during training.}\label{fig:dropout}\end{figure}

The historical model used dropout with probability 0.50. Dropout discourages dependence on particular hidden units and can reduce overfitting~\cite{srivastava,baldi}. A probability of 0.50 is a common choice, but does not universally maximize useful regularization. Figure~\ref{fig:dropout} shows the original schematic.

\subsection{Parameter Updates}
Training was reported to use Nesterov momentum~\cite{sutskever} for 250 epochs, with learning rates 0.003 from epoch 0, 0.0003 from epoch 150, and 0.00003 from epoch 220. The momentum coefficient, random seeds, and complete optimizer settings are unavailable. No convergence or superiority claim can be established for this implementation from the description alone.

\subsection{Addressing Class Imbalance}
The historical procedure augmented underrepresented classes and subsampled overrepresented classes to form a balanced training subset. The number of examples retained per class is not reported. The PDF also does not establish whether the split preceded augmentation or whether images from the same patient were kept in a single partition. These details matter because leakage can inflate validation results.

\section{Results}
\begin{figure}[t]\centering\includegraphics[width=.68\linewidth]{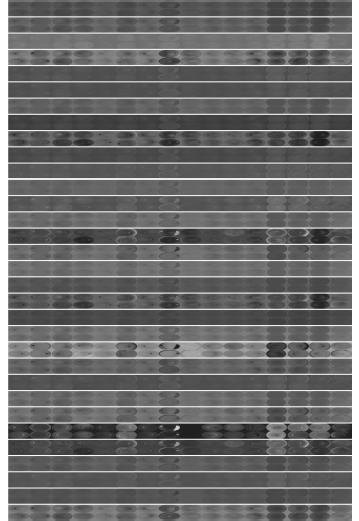}\caption{First-layer convolutional activations reproduced from the original manuscript.}\label{fig:activations}\end{figure}

The historical model was developed using Theano~\cite{theano}. Figure~\ref{fig:activations} reproduces the reported first-layer activation visualization. No weights or input identifiers were available to regenerate it.
\subsection{Visualizing Hidden Layers}
The visualization illustrates internal responses but does not establish that particular units detect clinically meaningful lesions.

\subsection{Evaluation Metrics}
Let $O_{ij}$ count images with true label $i$ and predicted label $j$. Accuracy is $\sum_i O_{ii}/n$, where $n=\sum_{ij}O_{ij}$. Per-class precision and recall are
\begin{equation}P_i=\frac{O_{ii}}{\sum_k O_{ki}},\qquad R_i=\frac{O_{ii}}{\sum_k O_{ik}}.\end{equation}
For binary evaluation, labels 1--4 are merged into DR and label 0 is no DR. Binary sensitivity is the fraction of true DR images predicted as any DR class. Sensitivity and overall accuracy are different metrics.

For $N=5$ severity classes, quadratic weights and expected counts are
\begin{equation}w_{ij}=\frac{(i-j)^2}{(N-1)^2},\qquad E_{ij}=\frac{r_i c_j}{n},\end{equation}
where $r_i=\sum_j O_{ij}$ and $c_j=\sum_i O_{ij}$. Quadratic weighted kappa is
\begin{equation}\kappa=1-\frac{\sum_{ij}w_{ij}O_{ij}}{\sum_{ij}w_{ij}E_{ij}}.\end{equation}

\subsection{Confusion Matrix and Corrected Performance}
Table~\ref{tab:confusion} is transcribed without changing any cell. Rows are true labels and columns are predicted labels, as indicated in the original figure. Its row sums are 2,300, 200, 500, 90, and 100, giving $n=3,190$. This is 9.08\% of the 35,126-image dataset. The historical statement that approximately 10\% was used for validation does not specify how this particular subset was selected.
\begin{table}[t]\centering\caption{Historical confusion matrix. Rows: true labels. Columns: predicted labels.}\label{tab:confusion}\begin{tabular}{crrrrr}\toprule True $\backslash$ Pred. & 0 & 1 & 2 & 3 & 4\\\midrule 0 & 2186 & 47 & 29 & 31 & 7\\1 & 84 & 79 & 34 & 3 & 0\\2 & 197 & 68 & 210 & 18 & 7\\3 & 5 & 2 & 17 & 51 & 15\\4 & 6 & 0 & 8 & 37 & 49\\\bottomrule\end{tabular}\end{table}
\begin{table}[t]\centering\caption{Per-class metrics recalculated from Table~\ref{tab:confusion}.}\label{tab:classmetrics}\begin{tabular}{crrr}\toprule Class & Precision & Recall & Support\\\midrule 0 & 0.882 & 0.950 & 2300\\1 & 0.403 & 0.395 & 200\\2 & 0.705 & 0.420 & 500\\3 & 0.364 & 0.567 & 90\\4 & 0.628 & 0.490 & 100\\\bottomrule\end{tabular}\end{table}
The diagonal contains 2,575 correct predictions, giving five-class accuracy $2575/3190=80.72\%$. After merging labels 1--4, the binary counts are true negatives 2,186, false positives 114, false negatives 292, and true positives 598. Binary accuracy is $(2186+598)/3190=87.27\%$, sensitivity is $598/890=67.19\%$, and specificity is $2186/2300=95.04\%$. The matrix gives quadratic weighted kappa $\kappa=0.7267549$, rounded to 0.727. Table~\ref{tab:classmetrics} gives the corresponding per-class metrics.

These values supersede the historical manuscript's approximate five-class accuracy of 85\% and binary accuracy of 95\%. The original abstract also conflated binary accuracy with sensitivity. The 95\% figure is close to the matrix-derived specificity, but its provenance cannot be inferred from that numerical similarity. The manuscript separately reported kappa 0.74 and ensemble kappa 0.754. Neither historical claim can be verified from the available matrix, and no ensemble predictions are available. They are recorded here as unverified historical results, not as the performance supported by Table~\ref{tab:confusion}.

\subsection{Limitations and Reproducibility}
The arithmetic audit does not verify the original experiment or the accuracy of the transcribed historical counts. The available PDF does not provide patient-level split identifiers, trained weights, predictions, confidence intervals, the exact balanced training subset, or a complete executable architecture. The activation and initialization descriptions contain unresolved implementation ambiguities. Training/validation separation before augmentation and separation of the two eyes of a patient cannot be confirmed. Consequently, statistical uncertainty, leakage risk, and reproducibility cannot be resolved from this record.

The model's recall is low for mild and moderate DR (0.395 and 0.420). Binary sensitivity of 0.672 indicates substantial missed disease in this validation matrix. The results do not establish screening safety, generalization to other populations or cameras, or readiness for clinical use. This revision is a correction and reconstruction of historical reporting, not a replication or a contemporary benchmark.

\section{Conclusion and Future Work}
The historical work describes a CNN pipeline for DR severity grading using color fundus photographs, augmentation, normalization, denoising, and class balancing. Recalculation from its 3,190-image confusion matrix gives 80.72\% five-class accuracy, 87.27\% binary accuracy, and quadratic weighted kappa 0.727. Performance differs substantially across classes, with limited recall for early disease. Further work requires reproducible code, verified patient-level splits, complete model specifications, and external evaluation before stronger performance or clinical claims are justified.

\section*{Acknowledgment}
The authors thank the California HealthCare Foundation, EyePACS, and Kaggle for making the dataset available, and the developers and contributors of Theano for their work on the software.

\end{document}